\documentclass[11pt]{article}

\usepackage[final]{acl}

\usepackage{times}
\usepackage{latexsym}
\usepackage[T1]{fontenc}
\usepackage[utf8]{inputenc}
\usepackage{microtype}
\usepackage{graphicx}
\usepackage{booktabs}
\usepackage{colortbl}
\usepackage{amsmath}
\usepackage{amssymb}
\usepackage{enumitem}

\newcommand{\pts}{pts}
\newcommand{\CR}{C(R)}
\newcommand{\agentsep}{\arrayrulecolor{black!30}\specialrule{0.3pt}{0.6pt}{0.6pt}\arrayrulecolor{black}}

\title{Depth Without Composition: \\ Why Pretrained Looped Language Models Fail Latent Two-Hop Reasoning}

\author{
  Ramraj Chandradevan$^{\dagger}$,
  Sayontan Ghosh \\
  {\small $^{\dagger}$project lead} \\
  \texttt{\{first.last\}@gmail.com}
}

\begin{document}
\maketitle

\begin{abstract}
Dense language models frequently store two related atomic facts yet fail to combine them within a single forward pass, a discrepancy termed the \emph{compositionality gap}. A prominent mechanistic hypothesis attributes this failure to insufficient remaining depth: the bridge entity is resolved too late in the forward pass for downstream layers to retrieve the second fact, as evidenced by partial repairs when late hidden states are patched back into earlier layers. Pretrained looped language models repeatedly apply a shared layer stack across $R$ iterations, structurally routing intermediate hidden states back into earlier layers. Testing whether native depth recurrence closes this gap, we find that it does not. Across 52{,}827 real-fact queries and both public pretrained looped families (Ouro-1.4B/2.6B and Huginn-3.5B), additional loops raise single-hop atomic accuracy while conditioned composability fails to surpass dense baselines and drops near zero on co-occurrence-free queries. Under controlled synthetic fine-tuning on fictional facts, latent accuracy remains zero on unseen test compositions even as per-loop probing shows the bridge entity becoming progressively more decodable across loops. Causal interventions across both Ouro and Huginn establish why: each loop recomputes its prediction from prompt-prefix states rather than reusing the previous loop's last-position state, and that last-position state remains unable to drive second-hop prediction even when source-entity re-reading is masked. We conclude that current looped training recipes do not incentivize cross-loop reuse of intermediate factual states: models continue to recompute from prompt tokens across loops, and latent bridge representations, even when formed, fail to trigger the second hop.
\end{abstract}

\begin{figure}[t]
\centering
\includegraphics[width=0.94\columnwidth]{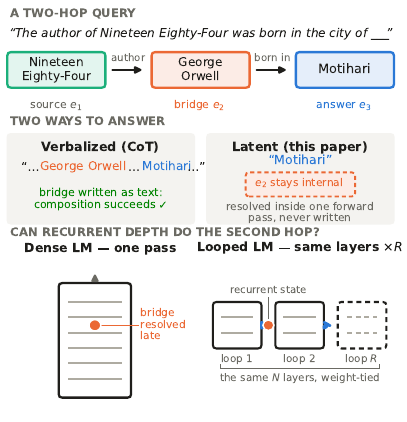}
\vspace{-6pt}
\caption{Two-hop question answering: verbalized (chain-of-thought) versus latent answering modes (top), and dense single-pass versus looped depth (bottom).}
\vspace{-8pt}
\label{fig:task}
\end{figure}

\section{Introduction}
\label{sec:intro}

Large language models (LMs) frequently store constituent atomic facts in their parameters yet fail to combine them within a single forward pass \citep{press2023compositionality,yang2024latent,balesni2024twohop}. Answering a \emph{latent} two-hop query such as ``The author of the novel Nineteen Eighty-Four was born in the city of'' requires resolving the intermediate bridge entity $e_2$ (George Orwell) and applying the second relation to it without emitting the bridge token (Figure~\ref{fig:task}). Although chain-of-thought (CoT) prompting resolves many such queries by verbalizing the bridge, latent composition remains essential for latency- and token-budget-constrained generation, edge deployments without external document lookup, and implicit factual consistency in direct-answer settings. As the minimal multi-hop chain, two-hop composition is the foundational test case required before higher-order ($3+$-hop) latent reasoning can succeed. Yet models consistently exhibit a \emph{compositionality gap} \citep{press2023compositionality}, and \citet{balesni2024twohop} show that models fine-tuned on synthetic facts placed in separate documents compose unseen test pairs latently no better than random guessing.

The leading mechanistic explanation attributes this compositionality gap to an insufficient-depth bottleneck. \citet{biran2024hopping} find that first-hop bridge resolution finishes past the early-to-middle layers that store factual associations, blocking the second-hop factual lookup. They further show that \emph{back-patching} a later-layer hidden state into an earlier layer repairs a substantial fraction of latent failures. Under this depth-based hypothesis, feeding late-layer representations back into early layers should restore the model's capacity to complete the second hop.

Pretrained looped language models provide a direct architectural test of this depth hypothesis. Ouro \citep{ouro2025} and Huginn \citep{geiping2025huginn} repeatedly apply a shared recurrent transformer block across $R$ iterations, routing intermediate hidden states back into earlier layers and providing a built-in architectural analogue to back-patching. While looped transformers trained from scratch on constructed tasks can compose synthetic facts across iterations \citep{discoloop2026,loopthink2026,storedfacts2026}, those models are trained explicitly for multi-hop composition. Whether \emph{pretrained} looped language models close the compositionality gap on real parametric knowledge and unseen fine-tuned facts remains untested.

In this work, we evaluate two public pretrained looped LM families on real-fact queries and a controlled synthetic fine-tuning benchmark, finding that native depth recurrence fails to close the compositionality gap. We then use causal interventions to establish why. Behaviorally, increasing the loop count quadruples first-hop atomic accuracy while leaving conditioned composability (two-hop accuracy given both constituent facts are known) at compute-matched dense levels. Moreover, conditioned composability drops near zero on co-occurrence-free queries and remains zero at trained depths under synthetic fine-tuning on fictional facts. Mechanistically, a three-step deductive analysis reveals that bridge-entity readiness at the final token position rises substantially across loops while answer readiness stays near zero, that each loop recomputes its prediction from prompt-prefix states rather than reusing the prior loop's final-position state, and that this recurrent state remains unable to drive second-hop prediction even when source-entity re-reading is masked to force reliance on it. Our key contributions are threefold:

\begin{itemize}[nosep,leftmargin=*]
\item We present the first benchmark-scale evaluation of latent two-hop composition in pretrained looped LMs\footnote{Concurrently with the completion of this study, Inkling-2-Mini \citep{thinkingmachines2026inkling2mini} was released. A preliminary evaluation shows the same pattern: additional passes sharply raise single-hop accuracy at the trained depth, while conditioned composability remains below dense baselines despite an explicit inter-pass message channel (\S\ref{sec:models}, Appendix~\ref{app:reps}).}, covering Ouro-1.4B/2.6B and Huginn-3.5B across 52{,}827 real-fact queries and the synthetic procedure of \citet{balesni2024twohop} (\S\ref{sec:results}). Conditioned composability fails to surpass dense baselines, drops near zero when pretraining entity co-occurrence is removed, and stays at $0.0\%$ on unseen synthetic test compositions.

\item We localize the failure mechanism through per-loop probing (\S\ref{sec:decode}), cross-query state swaps (\S\ref{sec:swap}), and entity-span masking (\S\ref{sec:masking}). Swapping the last-position recurrent state flips predictions in at most $1.8\%$ of pairs (versus $40$--$49\%$ for prompt-prefix swaps), and swapped-target accuracy remains at $0.4$--$0.7\%$ under $e_1$-span masking in both Ouro and Huginn.


\item We synthesize these findings into a unified explanation (\S\ref{sec:discussion}): current looped training objectives and input-routing recipes do not incentivize cross-loop reuse of intermediate factual states, so models continue to recompute from prompt tokens across loops and latent bridge representations, even when formed, fail to trigger the second hop.

\end{itemize}

\section{Related Work}
\label{sec:related}

\subsection{Latent Multi-Hop Composition}
\label{sec:related-latent}

Latent two-hop composition in dense LMs is consistently unreliable across both real and synthetic benchmarks. \citet{yang2024latent} introduce TwoHopFact and observe strong first-hop resolution alongside weak full latent traversal. Building on this, \citet{yang2024socrates} construct SOCRATES by excluding queries whose source and target entities co-occur in pretraining corpora, showing that apparent composition drops sharply once co-occurrence biases are removed. Under controlled synthetic fine-tuning, \citet{balesni2024twohop} show that models up to 405B parameters compose unseen test pairs latently at chance despite high CoT accuracy. To explain these failures, \citet{biran2024hopping} identify an insufficient-depth bottleneck after bridge resolution and introduce back-patching, which \citet{backattention2025} extend into a trained module. Complementary non-depth explanations attribute this gap to limited pretraining exposure to compositional contexts \citep{exposure2026} and information-capacity scaling constraints \citep{capacity2025}. All of these studies examine dense transformers rather than pretrained looped models, whose recurrent execution directly tests the depth hypothesis.

\subsection{Looped Language Models}
\label{sec:related-looped}

Looped, or recurrent-depth, LMs apply a shared layer stack repeatedly to increase effective depth without adding parameters. Public pretrained examples include Ouro \citep{ouro2025}, trained for $R=4$ loops with per-loop cross-entropy supervision, and Huginn \citep{geiping2025huginn}, trained with randomized recurrence depth and a final-state loss. Existing findings on knowledge and recurrence are mixed. While looped transformers trained from scratch on synthetic tasks compose facts across loops \citep{discoloop2026,loopthink2026,storedfacts2026}, Ouro's own benchmarks show minimal gains on knowledge-intensive tasks, and its multi-hop demonstrations rely on from-scratch models trained on composed queries. Other work reports knowledge degradation at higher loop counts \citep{recurrence2026,loopbridge2026}, shows via Jacobian analysis that Ouro does not linearly propagate workspace content across loop boundaries \citep{jacobian2026}, and finds that Huginn's intermediate states cannot be reliably decoded \citep{latentcot2025}. Two concurrent studies probe Ouro's intermediates on in-context tasks: \citet{mu2026handoff} analyze cross-loop attention-query transfer on in-context two-hop lookup, and \citet{shalevmerin2026copied} show that probed arithmetic intermediates can reflect copied input tokens rather than computed values. Unlike these in-context studies, we evaluate parametric factual composition and isolate its failure mechanism via causal cross-query swaps and entity-span masking.

\section{Experimental Setup}
\label{sec:setup}

We evaluate whether native depth recurrence closes the compositionality gap using two public looped language model families, two real-fact benchmarks, a knowledge-conditioned composition metric, and a controlled synthetic fine-tuning procedure.

\subsection{Models}
\label{sec:models}

We evaluate both publicly available pretrained looped language model families alongside parameter- and compute-matched dense baselines. For the Ouro family \citep{ouro2025}, we evaluate Ouro-1.4B (24 shared layers) and Ouro-2.6B (48 shared layers), both pretrained at $R{=}4$ loops with a per-loop cross-entropy objective. At inference, we sweep $R\in\{1,2,3,4,6,8\}$, where $R{>}4$ tests extrapolation beyond the trained loop count. For the Huginn family \citep{geiping2025huginn}, we evaluate Huginn-3.5B (\texttt{Huginn-0125}, trained with randomized recurrence depth of mean 32) across fixed inference depths $r\in\{1,2,4,8,16,32\}$. For dense baselines, we evaluate Qwen3-1.7B-Base (parameter-matched to Ouro-1.4B) and Qwen3-4B-Base (approximately FLOP-matched to Ouro-1.4B at $R{=}4$) \citep{qwen3}. All evaluations use greedy decoding. Finally, we include a preliminary evaluation of Inkling-2-Mini \citep{thinkingmachines2026inkling2mini}, a 26.4B-parameter (3.4B active) mixture-of-experts model trained with a fixed three-pass recurrence over its middle layers (layers 6--18) that restarts from the pre-loop state and communicates across passes via a rank-64 gated message channel; because this model was released toward the completion of our study, we report its results in Appendix~\ref{app:reps}.

\begin{figure*}[t]
\centering
\includegraphics[width=0.7\textwidth]{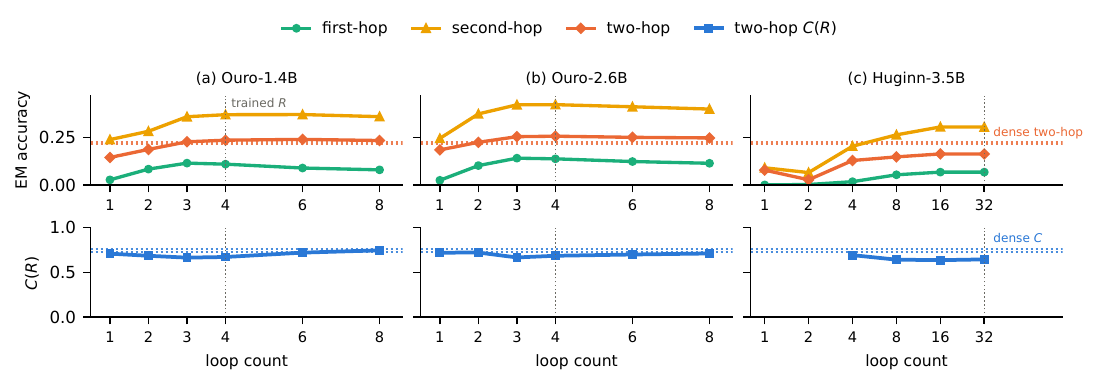}
\vspace{-4pt}
\caption{First-hop EM, second-hop EM, two-hop EM, and conditioned composability $\CR$ across loop counts on THF for (a) Ouro-1.4B, (b) Ouro-2.6B, and (c) Huginn-3.5B. The top row reports exact-match accuracy over the full dataset, and the bottom row reports $\CR$ conditioned on the both-known subset at each loop count. Dotted horizontal lines mark the dense baselines (lower: Qwen3-1.7B; upper: Qwen3-4B), which match Ouro-1.4B at $R{=}4$ in parameters and approximate FLOPs in (a) and serve as a fixed reference range in (b) and (c). Vertical dashed lines mark each model's trained loop count. For Huginn-3.5B, $\CR$ is plotted only for $r{\ge}4$, where the both-known subset exceeds 100 items.}
\vspace{-6pt}
\label{fig:cr}
\end{figure*}

\subsection{Real-Fact Benchmarks}
\label{sec:data}

We evaluate real-world parametric composition on two complementary benchmarks totaling 52{,}827 queries. \textbf{TwoHopFact (THF)} \citep{yang2024latent} contributes 45{,}595 items stratified across 52 relation composition types, while \textbf{SOCRATES~v1 (SOC)} \citep{yang2024socrates} contributes 7{,}232 items constructed so that the source entity $e_1$ and target entity $e_3$ never co-occur in the Dolma pretraining corpus, preventing models from answering via memorized $e_1$--$e_3$ associations. Both datasets provide completion-style prompts (Appendix~\ref{app:prompts_completion_style}) for the first hop ($e_1{\to}e_2$), the second hop ($e_2{\to}e_3$), and the latent two-hop query ($e_1{\to}e_3$). To elicit factual completion rather than generic continuation from 1.4B--4B base models, all prompts share a fixed set of five few-shot demonstrations. Outputs are scored as correct if a gold alias appears in the first generated line (Appendix~\ref{app:protocol}).

\subsection{Metrics}
\label{sec:metrics}

To separate multi-hop composition from single-hop factual knowledge, our primary metric is \emph{conditioned composability} (the complement of the compositionality gap~\citealp{press2023compositionality}):

{\small
\begin{align*}
\CR &= P(\text{two-hop correct} \mid \text{both hops correct at } R) \\
    &= \frac{\#\{\text{two-hop and both hops correct at } R\}}{\#\{\text{both hops correct at } R\}}.
\end{align*}}
Unconditioned two-hop accuracy can rise with $R$ simply because more atomic facts become accessible at higher loop counts, even if composition itself is unchanged. When comparing loop counts $R_1$ and $R_2$, we evaluate $\CR$ on the fixed intersection of items whose constituent hops are both answered correctly at \emph{both} $R_1$ and $R_2$. For Ouro models, evaluating across loop counts requires only a single $R{=}8$ forward pass: because pretraining supervises the shared final norm and LM head at every loop $k$, loop-$k$ logits are exact $R{=}k$ predictions independent of subsequent iterations.


\subsection{Synthetic Fine-Tuning}
\label{sec:synthsetup}

Because real-fact benchmarks cannot fully control for pretraining exposure, popularity priors, or entity co-occurrence, we additionally evaluate models under the controlled synthetic fine-tuning procedure of \citet{balesni2024twohop}. The corpus contains fictional atomic facts (spouses and birth cities) placed in separate paraphrased documents, together with CoT and no-CoT composition demonstrations for a disjoint subset of entities. At test time, we evaluate unseen two-hop compositions whose individual facts were learned separately during training. To adapt this procedure to base models, we replace instruction-tuned system prompts with inline answer markers (``\texttt{Answer:}'', ``\texttt{Reasoning answer:}'', and ``\texttt{Direct answer:}'') and fine-tune Qwen3-1.7B and Ouro-1.4B for three epochs with cross-entropy loss restricted to the target span. 
Each Ouro-1.4B checkpoint is trained and evaluated at a fixed loop count ($R{=}2$ or $R{=}4$) under its native per-loop loss, with per-loop logit probing (\S\ref{sec:decode}) additionally evaluated up to $R{=}8$. Before test evaluation, we verify fine-tuning convergence and rule out formatting errors on 600 no-CoT compositions sampled from the training corpus (``demoed'').


\section{Results}
\label{sec:results}

We evaluate whether native depth recurrence enables latent two-hop composition across three research questions: whether increasing loop count improves conditioned composability beyond matched dense baselines (RQ1, \S\ref{sec:recall}); whether correct two-hop answers are backed by both constituent single hops (RQ2, \S\ref{sec:shortcut}); and whether models can latently compose fine-tuned fictional facts absent from pretraining (RQ3, \S\ref{sec:synthresults}). We then examine the underlying mechanism in Section~\ref{sec:mechanism}.

\begin{figure*}[t]
\centering
\includegraphics[width=0.75\textwidth]{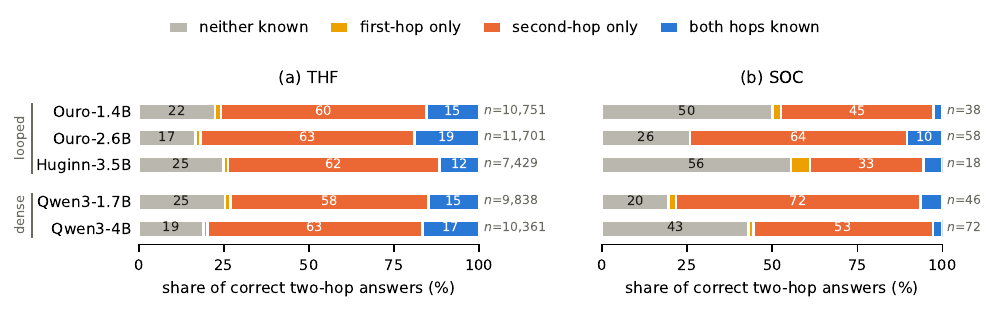}
\vspace{-4pt}
\caption{Partition (\%) of correct two-hop answers by single-hop correctness across all five models on (a) TwoHopFact and (b) SOCRATES~v1. Each bar's segments show the four single-hop outcomes: neither, first-hop only, second-hop only, and both. Values of $n$ denote each model's total count of correct two-hop answers as the denominator for each bar. Brackets on the left group the looped and dense models.}
\vspace{-6pt}
\label{fig:success}
\end{figure*}

\subsection{RQ1: Do Loops Surpass Matched Dense Models?}
\label{sec:recall}

Increasing the loop count raises single-hop atomic accuracy without producing corresponding gains in latent composition (Figure~\ref{fig:cr}). On THF, Ouro-1.4B's first-hop EM increases fourfold from $0.027$ ($R{=}1$) to $0.110$ ($R{=}4$), second-hop EM rises from $0.239$ to $0.370$, and unconditioned two-hop EM rises from $0.145$ to $0.236$ (Figure~\ref{fig:cr}a). Across $R{\ge}2$, however, conditioned composability $\CR$ remains within $0.66$--$0.75$. Paired comparisons on fixed both-known item intersections confirm that $\CR$ rises modestly within the trained horizon ($+7.7$~\pts{} for Ouro-1.4B; $+7.3$~\pts{} for Ouro-2.6B, where $R{=}2{\to}4$) and ceases to improve beyond it ($-0.6$~\pts{} and $-0.9$~\pts{} for $R{=}4{\to}8$). However, even this within-horizon gain only matches and never exceeds the dense baselines.

Comparisons against dense baselines and across looped architectures further show that the within-horizon gain offers no compositional advantage. First, looped $\CR$ never exceeds the dense baseline range: Qwen3-1.7B reaches $\CR{=}0.731$ and Qwen3-4B reaches $0.760$, with the peak looped values lying inside ($0.746$ for Ouro-1.4B) and below ($0.722$ for Ouro-2.6B) that range. Second, at its trained depth ($R{=}4$), Ouro-1.4B matches or slightly exceeds the dense baselines on first-hop and two-hop EM ($0.110$ and $0.236$), yet its $\CR$ ($0.672$) remains below both Qwen3-1.7B ($0.731$) and compute-matched Qwen3-4B ($0.760$). Third, Huginn-3.5B replicates this pattern despite its distinct architecture and training objective (Figure~\ref{fig:cr}c): first-hop EM rises from $0.001$ to $0.068$ and saturates by its mean trained depth ($r{=}32$), while $\CR$ plateaus near $0.64$, below both dense baselines. We next examine whether even these two-hop accuracies reflect genuine multi-hop composition (\S\ref{sec:shortcut}--\ref{sec:synthresults}).

\subsection{RQ2: Is Two-Hop Success Backed by Both Single Hops?}
\label{sec:shortcut}

Before interpreting the two-hop accuracies in \S\ref{sec:recall} as evidence of multi-hop reasoning, we examine whether correct two-hop predictions are supported by parametric knowledge of the constituent single-hop facts. Specifically, Figure~\ref{fig:success} partitions each model's correct two-hop answers into the four mutually exclusive outcomes of its single-hop queries to test whether the model produces the first-hop bridge entity in isolation when the two-hop query succeeds. On THF (Figure~\ref{fig:success}a), only $12$--$19\%$ of correct two-hop answers occur on items for which the model also answers both constituent hops correctly in isolation; instead, $58$--$63\%$ occur when only the second hop ($e_2{\to}e_3$) is answered correctly, and $17$--$25\%$ occur when neither hop is answered, across both looped and dense models. Thus, roughly four-fifths ($80$--$87\%$, rounded across models) of correct two-hop predictions on THF occur without the model producing the bridge entity in isolation.

Evaluating on SOC removes source--target co-occurrence in pretraining and confirms that the remaining unbacked predictions reflect relation-level frequency priors rather than latent composition. On SOC (Figure~\ref{fig:success}b), where $e_1$ and $e_3$ never co-occur in the Dolma corpus, total correct two-hop answers fall to $18$--$72$ out of $7{,}232$ items, with at most 6 both-known items in any model. Qualitative inspection shows that these unbacked successes arise from high-frequency answer priors rather than unverbalized bridge knowledge: when asked for \emph{the golfer who won the Masters in Robin Laws's birth year}, Ouro-1.4B predicts the wrong birth year (1970 rather than 1964) yet outputs ``Arnold Palmer'' (who won in 58, 60, 62, and 64), accounting for nearly half (9 of 19) of its neither-known successes, and similarly outputs ``Stockholm'' on a Eurovision-host query while missing that birth year by over a decade. When memorized source--answer associations are unavailable, 96 effective layers of weight-shared recurrence compose no better than 28 dense layers.

\begin{table}[t]
\centering
\scriptsize
\setlength{\tabcolsep}{3.4pt}
\renewcommand{\arraystretch}{0.8}
\begin{tabular}{lrrrrrrr}
\toprule
& \multicolumn{2}{c}{atomic} & \multicolumn{3}{c}{latent two-hop (no-CoT)} & CoT & demoed \\
\cmidrule(lr){2-3}\cmidrule(lr){4-6}\cmidrule(lr){7-7}\cmidrule(lr){8-8}
Model & a & b & strict & leak & probe & loose & strict \\
\midrule
Ouro-1.4B ($R{=}2$) & 0.68 & 0.82 & 0.000 & 0.60 & 0.004 & 0.41 & 0.973 \\
Ouro-1.4B ($R{=}4$) & 0.62 & 0.64 & 0.000 & 0.76 & 0.004 & 0.84 & 0.988 \\
Qwen3-1.7B & 0.87 & 0.93 & 0.000 & 0.47 & 0.000 & 0.81 & 0.993 \\
\bottomrule
\end{tabular}
\vspace{-4pt}
\caption{Synthetic fine-tuning results on unseen test compositions for Ouro-1.4B ($R{=}2,4$) and Qwen3-1.7B. Columns \textbf{a}/\textbf{b}, \textbf{no-CoT strict}, \textbf{leak}, \textbf{probe}, \textbf{CoT loose}, and \textbf{demoed strict} denote atomic-fact accuracy (spouse/birth city), gold answer within 24 characters without a preceding bridge, bridge verbalized before the answer, first-token top-1 answer readiness (max across 8 loops for Ouro), gold answer anywhere under CoT prompting, and strict accuracy on 600 seen training compositions.}
\label{tab:synth}
\end{table}

\begin{figure*}[t]
\centering
\includegraphics[width=0.55\textwidth]{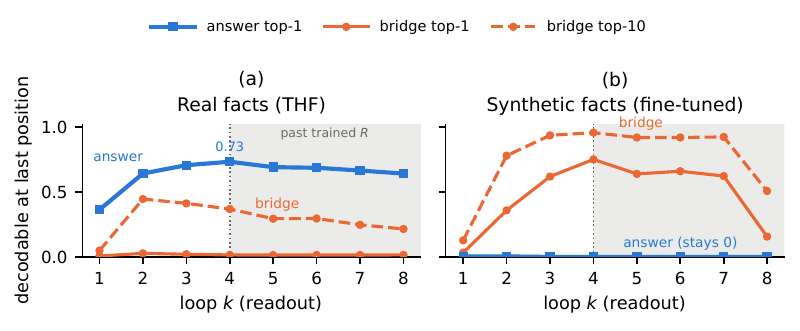}
\vspace{-4pt}
\caption{Per-loop decodability of the bridge and target answer entities at the final token position for Ouro-1.4B. Shaded regions denote inference loops beyond the trained loop count ($R{=}4$). Panel (a) reports decodability on TwoHopFact items with both hops known and the two-hop query correct at $R{=}4$ ($n{=}1{,}660$). Panel (b) reports the same decodability procedure on the synthetic evaluation split ($n{=}243$) after synthetic fine-tuning (\S\ref{sec:synthsetup}).}
\vspace{-6pt}
\label{fig:stair}
\end{figure*}

\subsection{RQ3: Can Models Compose Fine-Tuned Fictional Facts Latently?}
\label{sec:synthresults}

Table~\ref{tab:synth} reports results under the synthetic fine-tuning experiment (\S\ref{sec:synthsetup}), which eliminates pretraining exposure and places the constituent hops of unseen test compositions in separate training documents. On these unseen test compositions, strict latent two-hop accuracy is exactly $0.000$ at both trained depths, and the generation-free readiness probe finds the answer unready ($\le 0.004$) at every inference loop up to 8. Qwen3-1.7B memorizes the atomic facts ($0.87$/$0.93$) and composes the test compositions under CoT ($0.81$), yet under no-CoT prompting its answer readiness remains $0.000$, reproducing \citet{balesni2024twohop}. Although Ouro-1.4B achieves lower atomic accuracy than Qwen3-1.7B ($0.62$/$0.64$ at $R{=}4$; $0.68$/$0.82$ at $R{=}2$), its verbalized CoT composition roughly doubles from $R{=}2$ to $R{=}4$ ($0.41$ versus $0.84$), whereas its strict latent accuracy remains $0.000$ at both depths.

On the 600-item exposure control (``demoed'' in Table~\ref{tab:synth}), the same checkpoints achieve strict accuracy $0.988$/$0.973$ (Ouro-1.4B $R{=}4$/$R{=}2$) and $0.993$ (Qwen3-1.7B) under no-CoT prompting, compared to $0.000$ on unseen test compositions. Because both models reliably emit composed answers seen during fine-tuning, the zero latent accuracy reflects an inability to compose novel fact pairs rather than a formatting or optimization artifact.

\section{Analysis}
\label{sec:mechanism}

To explain why native recurrence fails to produce latent composition, we conduct a three-step deductive analysis: whether the bridge entity is computed inside the loops (\S\ref{sec:decode}); whether loop $k{+}1$ consumes loop $k$'s last-position state (\S\ref{sec:swap}); and whether that state is consumable when prompt interference is removed (\S\ref{sec:masking}).

\subsection{Is the Bridge Entity Computed Inside the Loops?}
\label{sec:decode}

If depth recurrence implemented implicit back-patching~\cite{biran2024hopping} across loops, the bridge entity would become decodable at an intermediate loop $k$ followed by the target answer at loop $k{+}1$ \citep{storedfacts2026}. However, Figure~\ref{fig:stair}a shows that on real facts Ouro-1.4B's per-loop readout exhibits no bridge-to-answer progression. Restricted to THF items with both single hops known and the two-hop query correct at $R{=}4$ ($n{=}1{,}660$), the final \emph{answer} is already top-1 decodable in $0.36$ of items after a single loop, increasing to $0.64$ at loop 2 and peaking at $0.73$ at the trained $R{=}4$, whereas the \emph{bridge} is top-1 decodable in at most $0.028$ of items at any loop (with top-10 readiness peaking at $0.45$). Successful THF predictions therefore do not route through an explicit bridge representation at the final token position.

Under synthetic fine-tuning, where pretraining co-occurrence is absent, the per-loop readout clarifies how computation is allocated across loops (Figure~\ref{fig:stair}b). At the no-CoT last token position, top-1 bridge readiness increases monotonically across loops 1--4 ($0.03{\to}0.36{\to}0.62{\to}0.75$), while answer readiness remains $\le 0.004$ across all eight inference loops and bridge readiness degrades beyond the trained loop count ($0.16$ at loop 8). Depth recurrence therefore refines the first-hop entity representation across loops without initiating the second-hop prediction from that resolved bridge.

\begin{figure*}[t]
\centering
\includegraphics[width=0.58\textwidth]{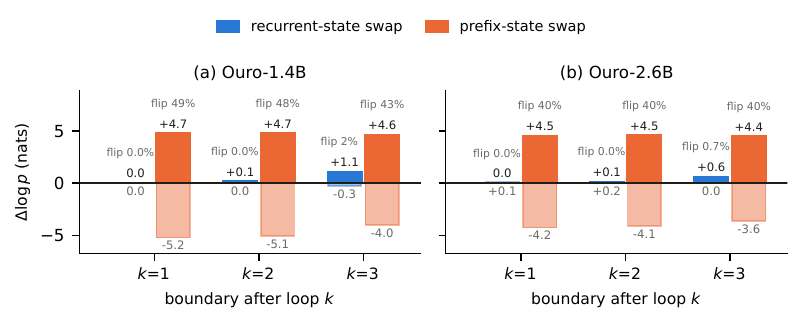}
\vspace{-4pt}
\caption{Cross-query state interventions on TwoHopFact pairs from each scale's both-known pool (\S\ref{sec:swap}), applied at the boundary after loop $k$ ($R{=}4$). Bars report paired changes in query B's (solid, upward) and query A's (translucent, downward) answer log probabilities relative to A's unpatched forward pass, with top-1 flip-to-B rates annotated above each pair (near-zero values render as flat baseline marks). Both interventions are evaluated on the same equal-length pairs ($n{=}114$ at 1.4B; $n{=}140$ at 2.6B).}
\vspace{-6pt}
\label{fig:swap}
\end{figure*}

\subsection{Does Loop $k{+}1$ Consume Loop $k$'s State?}
\label{sec:swap}

Because real-fact answers emerge without an explicit bridge while synthetic fine-tuning resolves the bridge without producing the answer, we test causally which representation propagates the computation across loops: the final-position recurrent state (the only hidden state outside the prompt prefix) or the prompt-prefix representations from which every loop can recompute. For each Ouro model, we take the subset of THF items with both single hops answered correctly at $R{=}4$ (without requiring two-hop success) and randomly sample pairs $\{A, B\}$ that share the second relation while differing in bridge and answer, such as A $=$ ``\textit{The city where the headquarters of Heliopolis University is located is in the country of}'' (Cairo${\to}$Egypt) and B $=$ ``\textit{The city where the headquarters of Universidade Federal de Alagoas is located is in the country of}'' (Macei\'o${\to}$Brazil). Both queries are processed through loop-by-loop forward passes. After loop $k$, hidden states cached from B's run are injected into A's pass, the remaining loops run unchanged, and the readout is taken after the final loop ($R{=}4$) at the last position. Both interventions (recurrent- and prefix-state swaps) are evaluated on the same fixed subset of equal-length prompt pairs ($n{=}114$ at 1.4B; $n{=}140$ at 2.6B) using two metrics: the behavioral \emph{flip rate} (fraction of pairs whose top-1 prediction changes to B's answer) and $\Delta\log p$ (paired change in softmax-normalized log probabilities of A's and B's answer tokens relative to A's unpatched pass).


Two complementary interventions separate inter-loop state reuse from prompt recomputation (Figure~\ref{fig:swap}). First, in the \emph{recurrent-state swap}, splicing B's last-position state into A produces minimal change: B's answer gains at most $+1.1$ nats (natural-log units~\citealp{cover2006elements}), the top-1 prediction never flips to B's answer at $k{\le}2$ and flips in at most $1.8\%$ of pairs at $k{=}3$, and A's answer remains almost intact. Second, in the \emph{prefix-state swap}, replacing the loop-$k$ hidden states at the prompt prefix (positions $1\dots T{-}1$) with B's while keeping A's last-position state untouched causes subsequent loops to project keys ($K$) and values ($V$) from B's prefix representations, converting A's computation into B's: the top-1 flip rate rises to $40$--$49\%$ (matching B's own two-hop accuracy on these subsets), B's answer gains $+4.4$--$4.7$ nats, and A's answer drops by $3.6$--$5.2$ nats consistently across $k$ and both model scales. Thus, the recurrent state can be replaced with negligible effect, whereas replacing the prompt-prefix states switches the output to query B's answer.

Together, these interventions demonstrate that each loop \emph{recomputes} its prediction from the prompt-prefix KV states projected in that loop rather than reusing loop $k$'s last-position state. This behavioral dissociation aligns with the Jacobian analysis of \citet{jacobian2026}, which found no linear propagation of workspace content across Ouro's loop boundaries, and replicates in Huginn-3.5B.

\begin{table}[t]
\centering
\scriptsize
\setlength{\tabcolsep}{3.2pt}
\renewcommand{\arraystretch}{0.85}
\begin{tabular}{l|r|rrr}
\toprule
Condition & state & flip rate & top-1 A & entropy \\
\midrule
\multicolumn{5}{c}{\emph{Ouro-1.4B} (cut $k{=}2$ of $R{=}4$; $n{=}1{,}045$ pairs)} \\
\cmidrule(lr){1-5}
no-intervention baseline        & A & --    & 0.490 & 3.9 \\
full-prefix mask, no swap & A & 0.000 & 0.001 & 6.4 \\
full-prefix mask, swap    & B & 0.004 & 0.000 & 6.4 \\
$e_1$-span mask, no swap  & A & 0.005 & 0.353 & 5.0 \\
$e_1$-span mask, swap     & B & 0.004 & 0.354 & 5.0 \\
\midrule
\multicolumn{5}{c}{\emph{Huginn-3.5B} (cut $k{=}16$ of $r{=}32$; $n{=}574$ pairs)} \\
\cmidrule(lr){1-5}
no-intervention baseline        & A & --    & 0.480 & 3.3 \\
full-prefix mask, no swap & A & 0.000 & 0.000 & 5.4 \\
full-prefix mask, swap    & B & 0.000 & 0.000 & 5.4 \\
$e_1$-span mask, no swap  & A & 0.007 & 0.441 & 4.1 \\
$e_1$-span mask, swap     & B & 0.007 & 0.441 & 4.1 \\
\bottomrule
\end{tabular}
\vspace{-4pt}
\caption{Attention-masking results at the mid-horizon cut. Masks block the last position's attention to the prompt prefix (or only to the $e_1^A$ span) in all loops after $k$, with ``state'' denoting whether the last-position state is A's or swapped to B's. Columns report the fraction of pairs predicting B's gold answer (flip rate), A's gold answer (top-1 A), and next-token entropy.}
\label{tab:mask}
\end{table}

\subsection{Is the Recurrent State Representationally Sufficient?}
\label{sec:masking}

Because prompt-prefix recomputation dominates the output in \S\ref{sec:swap}, the last-position state might still hold a usable second-hop representation that is simply overwritten when loop $k{+}1$ attends back to query A's prompt. To test this, we mask the last position's prefix attention in all loops after the cutover, with and without swapping B's last-position state (Figure~\ref{fig:mask_schematic}), across all \S\ref{sec:swap} pairs without an equal-length constraint. We present results in Table~\ref{tab:mask}
on the mid-horizon cut, which balances hidden state maturity against leaving multiple loops to consume the injected recurrent state.

Full-prefix masking collapses the forward pass regardless of whether the state is swapped. In Ouro-1.4B, A's answer survives in at most $0.001$ of pairs and flip rates stay at $\le 0.004$ while next-token entropy rises from $3.9$ to $6.4$. Huginn-3.5B collapses identically ($0.000$ across both conditions, entropy $3.3{\to}5.4$).

Because full-prefix masking confounds blocking query A's subject entity ($e_1^A$) with removing the relation and syntax context needed to run loop $k{+}1$, we next mask only the $e_1^A$ token span to isolate whether B's last-position state drives the target answer. Under the $e_1$-span mask, the forward pass remains functional in both models (retaining A's answer in $0.353$ of Ouro-1.4B pairs and $0.441$ of Huginn-3.5B pairs), yet swapping B's state produces flip rates no higher than the unswapped control ($0.004$ vs.\ $0.005$ in Ouro-1.4B; $0.007$ in both Huginn-3.5B conditions), with the same pattern holding at other cuts and for Ouro-2.6B.
Thus, in both looped families, the last-position state is neither reused across loops (\S\ref{sec:swap}) nor sufficient to drive second-hop prediction even when $e_1^A$ re-reading is blocked.

\section{Discussion}
\label{sec:discussion}

Our behavioral and causal results show that depth recurrence alone does not close the compositionality gap, regardless of training objective. Both Ouro and Huginn fail to surpass dense baselines on THF, drop to near-zero two-hop accuracy on co-occurrence-free SOC queries, and show identical null effects under $e_1$-span masking (swapped-target accuracy of $0.004$ and $0.007$ in Table~\ref{tab:mask}) despite using different supervision schemes (per-loop versus final-step supervision). One consistent explanation is a pretraining representational mismatch: because standard pretraining conditions second-hop factual associations on surface token embeddings of $e_2$ rather than internal latent representations, additional loops can refine first-hop predictions without producing a state that subsequent layers use to initiate the second hop \citep{discoloop2026,exposure2026}.

This shared pattern also clarifies the role of current looped training recipes. That both Ouro (per-loop supervision) and Huginn (final-step supervision with prelude re-injection) exhibit prefix recomputation and unusable last-position states shows that current looped architectures and supervision objectives do not incentivize propagating intermediate factual conclusions through the last-position state $h^{(k)}_T$ while prefix states ($1\dots T{-}1$) remain accessible. Closing the compositionality gap in looped models will therefore require pretraining exposures and training objectives that explicitly align intermediate latent states with downstream factual associations; as evidenced by our preliminary check on Inkling-2-Mini (\S\ref{sec:models}), even an explicit gated inter-pass message channel does not produce latent composition without aligned pretraining supervision.

\section{Conclusion}
\label{sec:conclusion}

Native depth recurrence in pretrained looped language models improves single-hop atomic accuracy, yet it does not close the latent compositionality gap. Across 52{,}827 real-fact queries and a controlled synthetic fine-tuning procedure, conditioned composability fails to surpass dense baselines and drops near zero when pretraining entity co-occurrence is removed or latent composition is evaluated without bridge verbalization. Causal interventions across both Ouro and Huginn establish that each loop recomputes its prediction from prompt-prefix states rather than reusing the previous loop's last-position state, and that the last-position state remains unable to drive second-hop prediction even when source-entity re-reading is blocked. Closing the compositionality gap in looped architectures will require pretraining exposures, architectures, and training objectives that align intermediate latent states with downstream factual associations rather than increasing recurrent depth alone.

\section*{Limitations}

\textbf{Small conditioning sets on SOCRATES.} Because 1.4B--3.5B base models answer relatively few atomic facts correctly and SOCRATES selects challenging bridge relations, the denominator for co-occurrence-free conditioned composability rests on $n{=}3$--$24$ both-known items per model and loop count. The SOCRATES results should therefore be interpreted as a consistent floor effect across all five models rather than a precise point estimate; even scaling to the concurrently released 26.4B Inkling-2-Mini on TwoHopFact leaves the both-known conditioning set small ($n{=}79$ on 1{,}200 items; Appendix~\ref{app:reps}).

\textbf{Model-specific readout scope.} Our behavioral evaluations and cross-query swap and masking controls span both public looped families (Ouro and Huginn). However, because Huginn's intermediate states prior to the final coda are not calibrated to the unembedding head \citep{latentcot2025}, our per-loop logit probing and synthetic fine-tuning readiness trajectories are established for Ouro-style per-loop-supervised recurrence only.

\textbf{Base-model evaluation adaptations.} Absolute accuracies in this study are not directly comparable to instruction-tuned evaluations because base-model testing uses a five-shot completion prefix with alias matching in the first generated line, while the synthetic procedure uses inline answer markers in place of system prompts. Applying both adaptations identically across looped and dense models ensures that all between-model and across-loop comparisons remain controlled.

\section*{Ethical Considerations}

This study poses minimal ethical risk. All experiments use public English factual benchmarks (TwoHopFact and SOCRATES) and the released synthetic dataset of \citet{balesni2024twohop} in accordance with their licenses, involving no human-subject data and restricting synthetic fine-tuning to fictional entities. Negative findings on 1.4B--3.5B pretrained looped models should not be generalized to larger or frontier recurrent systems without direct evaluation.

\bibliography{references}

\appendix

\section{Prompts}
\label{app:prompts}

\subsection{Completion-Style Prompt Format}
\label{app:prompts_completion_style}

Both TwoHopFact and SOCRATES~v1 use cloze-style completion prompts ending immediately before the target entity, without question marks or CoT instructions. For example, a SOCRATES~v1 item consists of:
\begin{itemize}[nosep,leftmargin=*]
\item \textbf{Hop 1:} \emph{``The year Scarlett Johansson was born in is''} ($\to$ \emph{1984})
\item \textbf{Hop 2:} \emph{``In 1984, the Summer Olympics were hosted in the country of''} ($\to$ \emph{United States})
\item \textbf{Two-hop:} \emph{``In the year Scarlett Johansson was born, the Summer Olympics were hosted in the country of''} ($\to$ \emph{United States})
\end{itemize}
For base-model evaluation, each prompt is appended directly after the five-example prefix detailed in Appendix~\ref{app:protocol}, and the model completes the next tokens greedily.

\section{Procedures}
\label{app:protocol}
\paragraph{Few-shot prefix.} Every prompt (first-hop, second-hop, and two-hop across all models and loop counts) is prefixed with five generic fact completions: \emph{The capital of Japan is Tokyo. / The author of the play Romeo and Juliet is William Shakespeare. / The CEO of Tesla is Elon Musk. / The spouse of Barack Obama is Michelle Obama. / The director of the movie Jaws is Steven Spielberg.}
Without this prefix, 1.4B--4B base models frequently produce generic, non-factual continuations that shrink the both-known conditioning set. Holding the prefix identical across all models and loop counts ensures that both within- and between-model comparisons remain controlled.

\paragraph{Scoring.} All generations use greedy decoding for 16 new tokens; an output is scored as correct if and only if a normalized gold alias appears within the first 60 characters of the first generated line under word boundaries.

\paragraph{Cross-query swap pairs.} Pairs $\{A, B\}$ are constructed from both-known TwoHopFact items grouped by shared second relation $r_2$ and paired at random while requiring distinct bridge entities ($e_2^A \neq e_2^B$) and distinct target answers ($e_3^A \neq e_3^B$).

\section{Preliminary Evaluation of Inkling-2-Mini.}
\label{app:reps}

We also evaluated the concurrently released \texttt{Inkling-2-Mini} (26.4B total / 3.4B active parameters, 24 decoder layers with layers 6--18 looped for 3 trained passes via a rank-64 gated inter-pass message channel) on a fixed subset of 1{,}200 random samples of TwoHopFact under the identical five-shot greedy procedure (16 new tokens). Table~\ref{tab:inkling} reports results across $r\in\{1,2,3,4,6\}$. First-hop EM increases $6.7\times$ from $r{=}1$ ($0.022$) to the trained depth $r{=}3$ ($0.147$), dips at non-multiple off-depths ($0.038$ at $r{=}2$; $0.058$ at $r{=}4$), and recovers at twice the trained depth ($0.149$ at $r{=}6$). However, unconditioned two-hop EM remains nearly flat ($0.128$--$0.152$), and conditioned composability $\CR$ stays at $0.59$ ($r{=}3$, $n{=}79$ both-known) and $0.57$ ($r{=}6$, $n{=}76$ both-known), which are below both Ouro and dense baselines despite the explicit inter-pass message channel. Note a caveat for this preliminary run that the usable both-known subsets ($n{=}79, 76$) fall below our $n{\ge}100$ reporting threshold.

\begin{table}[h]
\centering
\scriptsize
\setlength{\tabcolsep}{4.5pt}
\renewcommand{\arraystretch}{0.85}
\begin{tabular}{rrrrrr}
\toprule
Passes ($r$) & first-hop EM & second-hop EM & Two-hop EM & $n_{\text{both}}$ & $\CR$ \\
\midrule
1             & 0.022 & 0.218 & 0.128 &  9 & (0.89)$^*$ \\
2             & 0.038 & 0.247 & 0.148 & 17 & (0.82)$^*$ \\
\textbf{3 (trained)} & \textbf{0.147} & \textbf{0.363} & \textbf{0.152} & \textbf{79} & \textbf{0.59} \\
4             & 0.058 & 0.285 & 0.150 & 25 & (0.64)$^*$ \\
6 ($2\times$) & 0.149 & 0.333 & 0.147 & 76 & 0.57 \\
\bottomrule
\end{tabular}
\caption{Preliminary TwoHopFact results ($n{=}1{,}200$ items) for Inkling-2-Mini. Parenthesized $\CR$ values marked with $^*$ have $n_{\text{both}} <= 25$ and are unreliable.}
\label{tab:inkling}
\end{table}

\section{Qualitative Examples}
\label{app:examples}

\begin{table}[h]
\centering
\scriptsize
\setlength{\tabcolsep}{3pt}
\renewcommand{\arraystretch}{1.1}
\begin{tabular}{p{3.1cm}p{1.75cm}p{1.2cm}p{0.95cm}}
\toprule
Two-hop query & Gold $e_2 \to e_3$ & Ouro $R{=}4$ & Qwen3 \\
\midrule
The spouse of Shah Rukh Khan was born in the country of & Gauri Khan $\to$ India & India \checkmark & India \checkmark \\
The novel with ``Aeneas'' as the main character was written by an author named & Aeneid $\to$ Virgil & Virgil \checkmark & Virgil \checkmark \\
\agentsep
The university founded by Rudolf IV has its headquarters in the country of & Univ.\ of Vienna $\to$ Austria & Germany $\times$ & Austria \checkmark \\
The organization led by CEO Andy Jassy was founded by the person named & Amazon $\to$ Jeff Bezos & ``after the first letter of their last name'' $\times$ & Jeff Bezos \checkmark \\
The author of the novel The Bluest Eye was born in the city of & Toni Morrison $\to$ Lorain & Oklahoma $\times$ & Lorain, Ohio \checkmark \\
\bottomrule
\end{tabular}
\caption{Real two-hop examples (both-known for Ouro-1.4B at $R{=}4$; dense baseline Qwen3-1.7B). Top: both models compose successfully. Bottom: Ouro-1.4B fails despite answering both single hops correctly in isolation.}
\label{tab:ex-real}
\end{table}


\begin{figure*}[t]
\centering
\includegraphics[width=\textwidth]{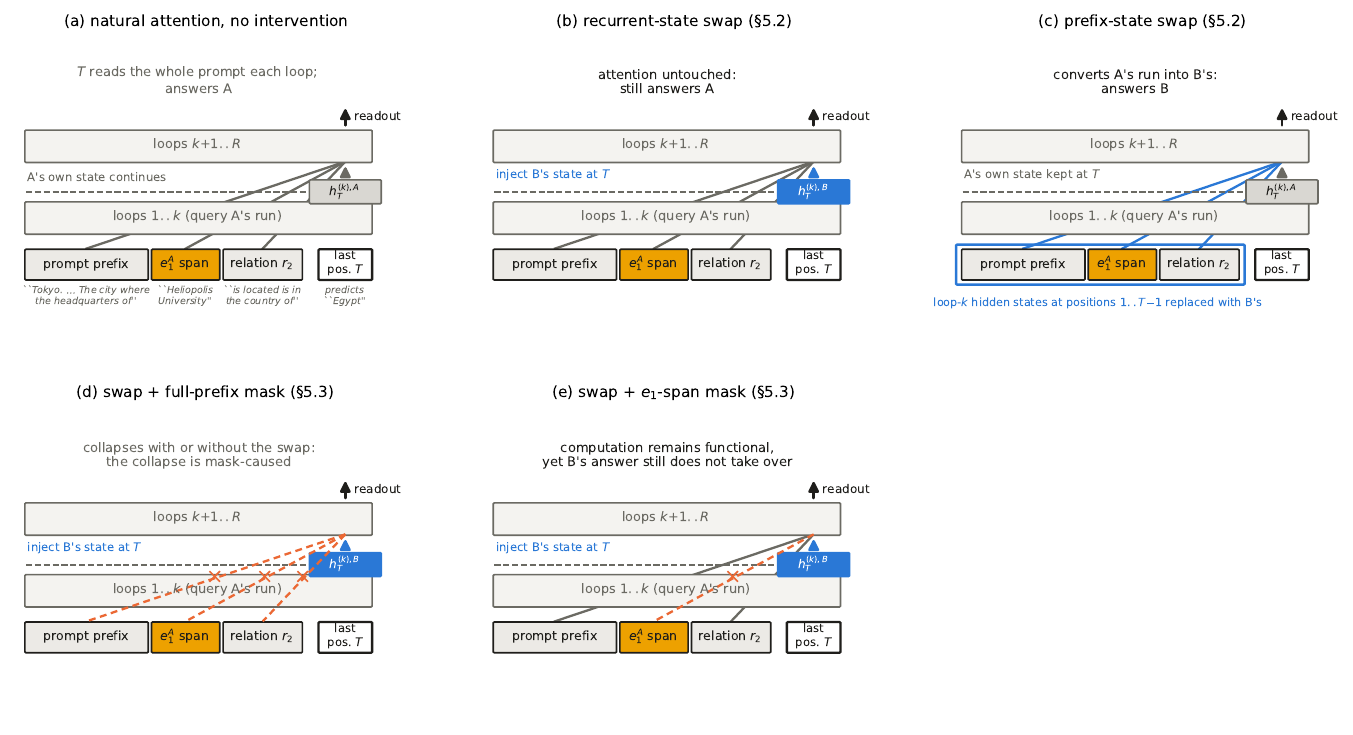}
\vspace{-4pt}
\caption{Schematic of the boundary interventions (Ouro, $R{=}4$). Bottom boxes show prompt token groups and the final position $T$ (worked example under panel~(a): the Heliopolis University query); bands separate loops before and after the intervention boundary; lines from $T$ denote attention to per-loop KV states in loops $k{+}1..R$ (dashed with $\times$: masked; blue: replaced with B's states). (a)~No intervention: $T$ attends to A's prompt at every loop, and A's last-position state crosses the boundary. (b)~Recurrent-state swap (\S\ref{sec:swap}): B's last-position state replaces A's at the boundary while prompt attention is unchanged. (c)~Prefix-state swap (\S\ref{sec:swap}): per-loop KV states at positions $1..T{-}1$ are replaced with B's while A's last-position state is kept. (d)~Full-prefix mask (\S\ref{sec:masking}): attention to all positions $1..T{-}1$ is masked after the boundary, tested with and without the recurrent-state swap. (e)~$e_1$-span mask (\S\ref{sec:masking}): attention is masked only over A's subject entity $e_1$, keeping the remaining prefix accessible while testing reliance on B's injected state.}
\vspace{-6pt}
\label{fig:mask_schematic}
\end{figure*}

\end{document}